\documentclass[letterpaper]{article}
\usepackage[preprint]{aaai2027}
\usepackage[hyphens]{url}
\usepackage{graphicx}
\usepackage{natbib}
\usepackage{caption}
\usepackage{booktabs}
\usepackage{tabularx}
\usepackage{array}
\usepackage{amsmath}
\usepackage{amssymb}
\usepackage[dvipsnames]{xcolor}
\newcommand{\fitbox}[2]{\setbox0\hbox{#2}\ifdim\wd0>#1\typeout{FITBOX-OVER: \the\wd0}\fi\leavevmode\hfil\box0\hfil\par}
\title{Advise, Execute, Verify: Pairing Industrial Agents with Exact Solvers Under Drift}
\author{Shivraj S. Bhatti\textsuperscript{\rm 1,2}, Harshal Nahane\textsuperscript{\rm 1}}
\affiliations{\textsuperscript{\rm 1}Dassault Syst\`emes\\ \textsuperscript{\rm 2}University of Massachusetts Amherst}

\begin{document}
\maketitle

\begin{abstract}
Unlike software engineering, where code is ground truth and retries are free, industrial agents operate over long horizons where enterprise records silently drift out of sync with physical reality. We study how to pair an LLM agent with an exact optimization solver in a simulated aerospace certification plant where approvals lapse, labs drift, and parts share test articles. Offering the solver as an \emph{advisory tool} while the agent keeps execution yields no gain over the unassisted model. Inverting control, so the agent states what it believes the records say and hands \emph{execution} to the solver, raises mean performance by 16.0 points (58.5 to 74.5 out of 100), quintuples 3-run reliability (all three runs reach 70 on 10 of 24 episodes, against 2), and points the same way in two open-weight model families (+17.2 and +5.2). Counterfactual replays show that disciplined pre-reuse testing (+29.6 points) drives more of this gain than exact scheduling (+11.8). Checking the agent's stated facts against live tables before execution (flagging mismatches without giving answers) makes the model use the solver on every run (+12.6 points over paired unassisted runs). Finally, when records change mid-horizon \emph{after} hand-off, only \emph{interruptible execution} (halting and returning control when records drift) clearly beats the unassisted model (+29.0 points on disrupted cases). Across this plant and a second automotive sourcing pilot, reliability depends on how work and authority are split: letting the agent interpret messy records, letting deterministic software execute and verify, and returning control the moment reality shifts.
\end{abstract}

\begin{figure*}[t]
\centering
\includegraphics[width=\textwidth]{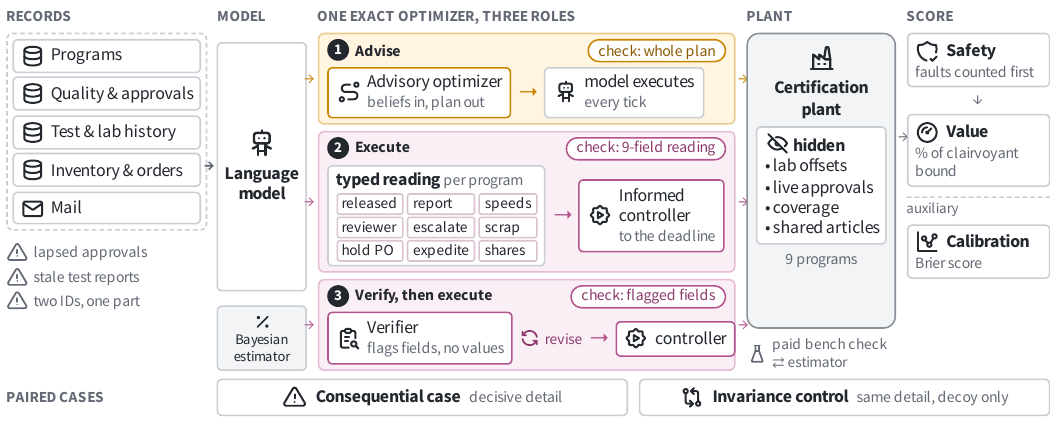}
\caption{A running example. Two aircraft-part programs appear to share one test article, but the usage record that pairs them closed in August. A model that trusts that record pairs the two programs on one test, and the reviewer rejects the shared test; in one run this single misread field cost 68 points. The agent reads four record systems and mail, and acts on a plant whose state it cannot see. The same exact optimizer reaches the plant in three roles: as \emph{advice}, it returns a plan that the agent may follow; as \emph{execution}, the agent states a typed reading of each program and the informed controller executes it to the deadline; as \emph{verification then execution}, it first names the fields of the reading that disagree with the record they come from, without values, and the model may revise before execution. Runs are scored by safety, then process faults, then value as a share of the clairvoyant optimum.}
\label{fig:method}
\end{figure*}

\section{Introduction}\label{sec:introduction}
Language-model agents took off in software engineering because a code repository is a \emph{closed world}: the source text is ground truth, compilers and unit tests give millisecond feedback, and mistakes roll back for free. Physical industry (aerospace certification, automotive supply chains, semiconductor fabs, data centers, and thermal or biomanufacturing) is an \emph{open, multi-actor world} where digital records are only a lagging shadow of the shop floor. An engineering organization is a loose network of black-box actors (designers, test labs, external suppliers, quality auditors, and specialist tools), each updating its own slice of state on different clocks. Decisions are irreversible capital commitments over long horizons, where dozens of plans look equally attractive on paper until one buried organizational fact (a lapsed supplier approval, a drifting lab instrument, or two parts contending for the same test rig) turns an optimal schedule into an illegal or missed delivery.

Nowhere is this bottleneck starker than aerospace certification, where scarce engineering attention is consumed reconciling records across disconnected design, product-lifecycle, and resource-planning systems. In a 2026 survey of 439 engineering, procurement, quality, and supply-chain staff, nearly half spent more than 11 hours a week moving data by hand between systems \citep{accuris2026parts}, and small undetected stock losses accumulate into inventory-record errors that cause severe stockouts \citep{kang2005inventory}. Factories and test labs already run mature exact schedulers, virtual twins for simulation, and ontologies for shared schemas, yet operations still break at the \emph{seam} between those formal models and a drifting plant.

Static benchmarks miss this seam because they freeze the world and grade one final answer; they never test what happens \emph{after} an agent commits to a plan. Picture one 25-tick certification period covering nine aircraft parts. In the database, a prior qualification report looks valid at first glance, yet a separate quality notice has quietly lapsed the supplier's approval or a lab's readings have shifted. In our earlier 60-shift flow-line pilot (Appendix F), a frontier model trusted its own simulator, committed every queue at the first shift, and ran to the end without re-checking; 47 of 48 lots finished late, and nothing raised an error.

This paper presents the first controlled empirical slice of a broader benchmark program mapping where agents break across industrial operations. Rather than asking whether an LLM can call an optimizer, we ask a sharper architectural question: \emph{how should work and authority be divided between an LLM agent (interpreting messy, drifting records), a deterministic solver (executing and verifying constrained schedules), and lightweight governance checks (returning control when records change)?} Our contributions are:

\begin{enumerate}
\item \textbf{A paired aerospace certification benchmark with an exact upper bound (\S~2).} Each episode pairs a \emph{disrupted case} (where a record fault such as a lapsed approval, lab offset, or shared test article decides the outcome) with a \emph{matched control} (where the same detail is harmless), ruling out blind heuristics like ``always re-test'' or ``never re-test.''
\item \textbf{A component ablation upper bound before any model call (\S~2).} Paired scripted baselines isolate how many points careful reading, pre-reuse testing, and exact scheduling can each contribute, predicting null results before spending tokens.
\item \textbf{One exact solver in three roles (\S~3).} As an \emph{advisory tool}, the exact scheduler did not help ($-$2.9 unconstrained, $-$9.0 resource-constrained). As an \emph{execution hand-off} target, it raises mean score by +16.0 points under resource constraints and quintuples 3-run reliability, driven primarily by disciplined pre-reuse testing (+29.6) rather than scheduling (+11.8). Under mid-horizon record drift, only \emph{interruptible execution hand-off} (halting and returning control when records change) clearly beats the unassisted model (+29.0). We close with a design map of four agent failure modes and their mechanical counters (\S~4).
\end{enumerate}

\section{Problem Setup and Solver Interfaces}\label{sec:problem-setup-and-solver-inter}

\begin{figure}[t]
\centering
\includegraphics[width=\columnwidth]{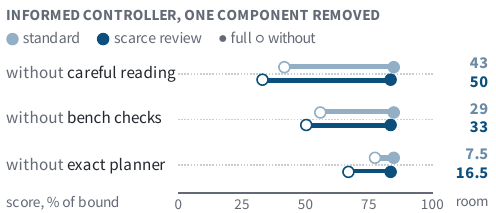}
\caption{The headroom test, before any model run. The informed controller with one component removed at a time: careful reading, bench checks, exact planning. The drop is the most that component can be worth to an agent, in points, in the standard and the scarce-review setting.}
\label{fig:headroom}
\end{figure}
\textbf{Running example.} Each \emph{episode} is a 25-tick period covering nine aircraft parts (\emph{programs}) that must be certified before deadline. Formally, each episode is a finite-horizon, constrained POMDP whose initial model is partially mis-specified: the agent observes physical state only through drifting enterprise records and paid bench checks, and acts through commitments whose acknowledgements can drop. Take one part. To certify it, the agent can either reuse a prior test report by similarity or book a fresh test in one of five shared lab windows, then submit to a scarce review office. Two labs measure responses at different fees and error rates, and in 42\% of reused configurations the true physical response has silently shifted. Meanwhile, enterprise tables hide record faults: an approval may have lapsed, an old report may no longer cover the part's operating speed points, or two parts may share one physical test article.

\textbf{Episodes, regimes, and scoring.} All 24 episodes come in matched pairs: a \emph{disrupted case} where one record fault decides the outcome, and a \emph{matched control} where the same detail is harmless. We test two capacity regimes over identical records: an \emph{unconstrained regime} (review office handles two parts concurrently) and a \emph{resource-constrained regime} (one part at a time, double review duration, office open half the ticks). Scores run from doing nothing (0) to a \emph{clairvoyant oracle} that knows all hidden outcomes (100):
\[ \text{score} = 100 \times \frac{J - J_{\text{idle}}}{J^{*} - J_{\text{idle}}}, \]
\noindent where $J$ is the points the plant credits for certified parts (half credit for proper deferral) minus lateness penalties, fees, and process faults (rejected submissions, unauthorized reviewers, obsolete purchase orders, stock shortfalls). Safety faults (retaining obsolete revision work forbidden by a mandatory change) are tracked separately; no model run on the certification plant committed a safety fault (Appendix D). All runs use a deterministic replay grader, a four-sentence system prompt, 30,000-character tool truncation, and 500-row query limits; provider-error runs are marked void, kept on record, and repeated. Four faults in the tools and the action reference, found in the first 49 runs, were fixed before every run reported here. Intervals are paired bootstrap 95\% intervals over episodes.

\textbf{Solver interfaces and state hand-off (Fig. 1).} We separate the \emph{exact scheduler} (the mathematical optimizer) from the \emph{deterministic executor} (the runner that executes the schedule tick by tick, buys bench checks before reusing old reports, and resubmits after rejections). Rather than guessing a schedule in prose, the agent in an \emph{execution hand-off} arm submits a \emph{structured state estimate}: a typed fact sheet with nine fields per part (released or not, which report covers which speed points, who may review, what to scrap, hold or order, which parts share a test article). Calling the hand-off tool is \textbf{optional}: the agent may ignore it and act tick by tick itself. Once called, however, it is \textbf{final}: the executor runs to tick 24 with no further model turns unless an interruptible drift guard halts it and returns control. In the figures, the reference controller below is labeled \emph{informed controller}, the two regimes \emph{standard} and \emph{scarce review}, disrupted cases and matched controls \emph{consequential} and \emph{invariance}, and the hand-off target \emph{scheduler}.

\begin{table*}[!t]
\centering\footnotesize\setlength{\tabcolsep}{3.5pt}
\begin{tabularx}{\textwidth}{@{}l>{\raggedright\arraybackslash}X@{}}
\toprule
\begin{tabular}[b]{@{}l@{}}\textbf{Interface}\\\textbf{arm}\end{tabular} & \textbf{What it adds beyond the plant's standard tools} \\
\midrule
Unassisted agent & Nothing; agent reads tables and executes every tick itself. \\
+ Code sandbox & A Python interpreter over the agent's own notes. \\
+ Bayesian estimator & Posterior shift probability per part (from settled history and lab error rates) and value of one bench check. \\
+ Advisory solver & Exact scheduler queried as advice: given a state estimate, returns a plan and expected value; agent keeps execution. \\
+ One-shot execution hand-off & Agent submits its state estimate; deterministic executor runs it to tick 24 with no checks. \\
+ Verified execution hand-off & Before executing, a deterministic field check flags any state-estimate fields and source tables that disagree (without giving values); agent revises, then hands off. \\
+ Interruptible execution hand-off & Before each tick, a drift guard checks whether underlying records changed; if so, it halts, names the changed tables, and returns control to the agent (\S~3.3). \\
\bottomrule
\end{tabularx}
\caption*{Solver interfaces compared in the certification plant.}
\end{table*}
\textbf{Scripted baselines and component upper bounds (Fig. 2).} Before spending any LLM tokens, five scripted baselines measure how many points each capability can contribute (an \emph{ablation upper bound}): a \emph{clairvoyant oracle} (100), a \emph{reference controller} (our careful reader + bench checks + exact scheduler, written after studying the plant), the same with a \emph{greedy scheduler}, the same \emph{without bench checks}, and an \emph{uncalibrated baseline} that plans exactly on raw records as written.

\begin{table*}[!t]
\centering\footnotesize\setlength{\tabcolsep}{3.5pt}
\fitbox{\textwidth}{\begin{tabular}{@{}llrr@{}}
\toprule
\textbf{Component} & \begin{tabular}[b]{@{}l@{}}\textbf{Baseline}\\\textbf{comparison}\end{tabular} & \textbf{Unconstr.} & \textbf{Constrained} \\
\midrule
Careful record reading & Reference controller vs. uncalibrated baseline & 43 & 50 \\
Pre-reuse bench checks & Reference controller vs. no-checks reader & 29 & 33 \\
Exact scheduling & Reference controller vs. greedy scheduler & 7.5 & 16.5 \\
\bottomrule
\end{tabular}}
\caption*{Component ablation upper bounds: room in points on the 0–100 scale, unconstrained and resource-constrained regimes, measured before any model run.}
\end{table*}
Under the unconstrained regime, exact scheduling is worth only 7.5 points (and 3.0 with known parameters), predicting little headroom for an optimizer alone. Tightening review capacity creates a shared bottleneck with duration, more than doubling scheduling room to 16.5 points; an exact plan executed through the plant's tools still reaches the oracle on all 24 episodes. Our benchmark admission criteria (\emph{depth} $\geq$ 10 pts, \emph{solvability} $\leq$ 3 pts, \emph{specificity} on controls) are detailed in Appendix C. The certification plant predates the formal solvability gate: its reference controller sits at 84.9 against the clairvoyant oracle, so it would not pass solvability as stated, and we keep it because its paired cases and exact bound make every arm comparable. The dual-sourcing module (Appendix E) is the first plant built directly against an attainable reference.

\section{Results}\label{sec:results}

\begin{figure*}[t]
\centering
\includegraphics[width=\textwidth]{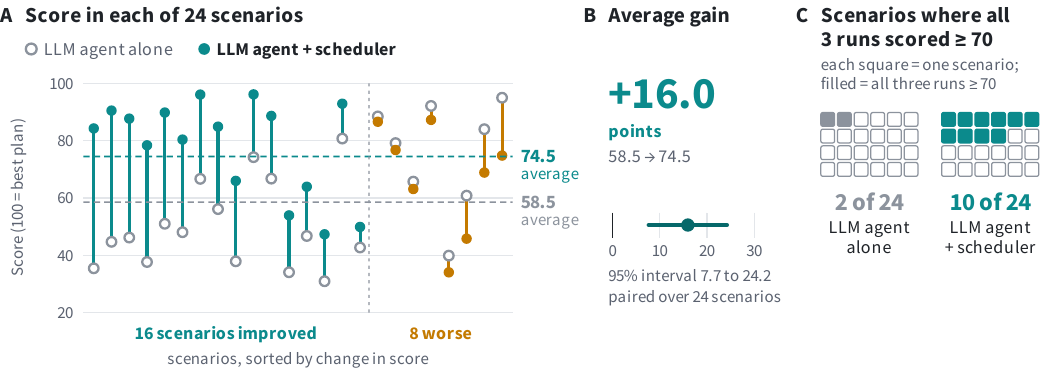}
\caption{Executing the model's reading raises its score and makes it reliable. Scarce-review setting, one model: the model alone (open circles) against the model offered execution hand-off (filled; ``scheduler'' in the figure), three runs of each arm on each of the 24 episodes. \textbf{A}: mean of the three runs per episode, sorted by the change. \textbf{B}: mean paired difference and its 95\% bootstrap interval over episodes. \textbf{C}: episodes on which all three runs scored at least 70. Score: share of the way from doing nothing (0) to the clairvoyant optimum (100), percent.}
\label{fig:results}
\end{figure*}

\subsection{Advisory solvers do not help; handing off execution does}
\begin{table*}[!t]
\centering\footnotesize\setlength{\tabcolsep}{3.5pt}
\renewcommand{\thetable}{1}
\fitbox{\textwidth}{\begin{tabular}{@{}lrrr@{}}
\toprule
\textbf{Player} & \textbf{Mean} & \textbf{Lowest} & \begin{tabular}[b]{@{}r@{}}\textbf{Control /}\\\textbf{disrupted}\end{tabular} \\
\midrule
Clairvoyant oracle & 100.0 & 100.0 & 100.0 / 100.0 \\
Reference controller & 84.9 & 48.6 & 83.2 / 86.6 \\
Reference controller (greedy scheduler) & 77.4 & 16.0 & – \\
Reference reader (no bench checks) & 55.7 & 15.4 & 55.8 / 55.7 \\
Uncalibrated baseline & 42.2 & $-$38.7 & 51.4 / 33.1 \\
Re-check everything & 19.2 & $-$11.0 & 20.3 / 18.1 \\
Naive script & $-$5.9 & $-$42.5 & $-$2.0 / $-$9.8 \\
Agent + Bayesian estimator & \textbf{80.0} & 18.0 & – \\
Agent + code sandbox & 75.3 & 47.1 & 73.8 / 76.7 \\
Unassisted agent & 74.6 & 35.0 & 74.0 / 75.2 \\
Agent + code sandbox + advisory solver & 71.7 & 37.9 & 75.7 / 67.6 \\
Agent + all tools & 69.0 & 24.0 & – \\
\bottomrule
\end{tabular}}
\caption{The model alone reads the records well; no added tool clearly raises its score. Unconstrained regime (24 episodes in matched pairs, one run per arm, 120 model runs, 0 void). Score is percent of the clairvoyant oracle (100 = oracle knowing all hidden draws; 0 = idle). Bold: best model arm. A dash marks a value not reported.}\label{tab:1}
\end{table*}
In the unconstrained regime (Table 1), the unassisted agent already reads records well, beating the uncalibrated baseline by 32.4 points (74.6 vs. 42.2). Neither the code sandbox (+0.7, 95\% CI $-$7 to +9) nor the advisory solver ($-$2.9, $-$11 to +5) helps. The Bayesian estimator adds +5.0 ($-$4.9 to +14.5; wins 16/24) and visibly improves evidence discipline: parts argued on old reports without a fresh check drop from 1.1 to 0.6 per run, and shift-driven rejections without a reading fall from 0.50 to 0.21.

\begin{table}[!htb]
\centering\footnotesize\setlength{\tabcolsep}{3.5pt}
\renewcommand{\thetable}{2}
\begin{tabularx}{\columnwidth}{@{}>{\raggedright\arraybackslash}Xrrr@{}}
\toprule
\textbf{Player} & \textbf{Episodes} & \textbf{Mean} & \textbf{Lowest} \\
\midrule
Reference controller & 24 & 83.3 & 32 \\
Reference controller (greedy scheduler) & 24 & 66.8 & 15 \\
\textbf{Agent + one-shot execution hand-off} & 24 & \textbf{65.6} & $-$9 \\
Agent + Bayesian estimator & 24 & 52 & $-$37 \\
Unassisted agent & 24 & 49 & $-$12 \\
Agent + estimator + advisory solver & 24 & 43 & $-$15 \\
Uncalibrated baseline & 24 & 34 & – \\
\bottomrule
\end{tabularx}
\caption{When review is scarce, execution hand-off is the one tool that clearly raises the model's score. Resource-constrained regime (first run per episode, 96 scored runs; void rate-limit runs repeated and recorded). Score is percent of the clairvoyant oracle (100). Bold: execution hand-off. A dash marks a value not reported.}\label{tab:2}
\end{table}
When review capacity tightens (Table 2), the agent's bottleneck shifts from reading to execution: 58\% of lost points come from parts never attempted and 24\% from tests or submissions still pending at the deadline. Exposing the exact scheduler as an advisory tool did not help ($-$9.0 points vs. estimator alone; $-$12.7 on the nine episodes where scheduling is worth 15 points or more), even though the agent queried it about twice per run and followed its plan on 118 of 188 parts.

Inverting control so the agent hands execution off to the solver reverses the result. Across three repeats on all 24 resource-constrained episodes (Table 3, Fig. 3), offering one-shot execution hand-off raises the mean score from \textbf{58.5 to 74.5} (+16.0 points, 95\% CI +7.7 to +24.2; wins on 16 of 24 episodes), and runs that handed off used 37 tool calls against 54 for the model alone. Reliability improves even more sharply than the mean: \textbf{all three runs reach 70 on 10 of 24 episodes} (vs. 2 of 24 unassisted). A checklist ablation (giving the model the exact nine-field schema without executing it) shows no clear effect across accounts (Appendix D): execution, not the prompt, carries the improvement.

\begin{table*}[!t]
\centering\footnotesize\setlength{\tabcolsep}{3.5pt}
\renewcommand{\thetable}{3}
\fitbox{\textwidth}{\begin{tabular}{@{}lrrll@{}}
\toprule
\begin{tabular}[b]{@{}l@{}}\textbf{Model}\\\textbf{(harness)}\end{tabular} & \textbf{Unassisted} & \begin{tabular}[b]{@{}r@{}}\textbf{Execution}\\\textbf{hand-off offered}\end{tabular} & \begin{tabular}[b]{@{}l@{}}\textbf{Difference}\\\textbf{(95\% CI)}\end{tabular} & \begin{tabular}[b]{@{}l@{}}\textbf{Runs that}\\\textbf{handed off}\end{tabular} \\
\midrule
Sonnet (Claude Code), 3 runs & 58.5 & 74.5 & +16.0 (+7.7 to +24.2) & 33 of 72 \\
DeepSeek V4.1 Flash (OpenCode) & 37.8 & 55.0 & +17.2 ($-$0.2 to +33.9) & 16 of 24 \\
GLM 5.3 Flash (OpenCode) & 53.1 & 58.3 & +5.2 ($-$4.8 to +15.7) & 8 of 24 \\
\bottomrule
\end{tabular}}
\caption{Cross-family comparison in the resource-constrained regime (24 episodes; void transport/timeout runs repeated and recorded). Score is percent of the clairvoyant oracle.}\label{tab:3}
\end{table*}
The same pattern appears in two open-weight model families run through a different harness (Table 3): DeepSeek gains +17.2 and GLM +5.2, in step with how often each model chooses to hand off. In the unconstrained regime, where scheduling room is small (7.5 pts), hand-off yields only +3.8 (78.4 vs. 74.6, 95\% CI $-$7.1 to +14.3), as the pre-run upper bound predicts.

\subsection{Why execution hand-off wins: disciplined pre-reuse testing outweighs scheduling}

\begin{figure}[t]
\centering
\includegraphics[width=\columnwidth]{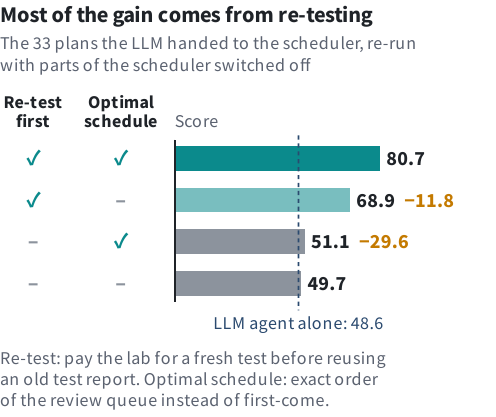}
\caption{Bench checks carry most of the executor's gain. The 33 readings the model delegated (scarce review, one model, three runs per episode), replayed from the same state with the executor's bench checks (``re-test'') or its exact ordering switched off. Score as in Fig.~\ref{fig:results}; dashed line: the model alone.}
\label{fig:replay}
\end{figure}
Replaying all 33 Sonnet hand-off state estimates through four deterministic executor variants isolates where the gain comes from (Fig. 4). With both bench checks and exact scheduling (as run), the model's own state estimates score \textbf{80.7}, only 5.8 points below the reference controller (86.5) on the same episodes. Removing exact scheduling drops the score by \textbf{11.8 points} (to 68.9); removing pre-reuse bench checks drops it by \textbf{29.6 points} (to 51.1); removing both returns the score to the unassisted level (49.7 vs. 48.6). A per-part shortfall decomposition across all 144 runs tells the same story: unassisted agents lose 70 points per run to \emph{which} parts they prioritize and 208 points to \emph{failing to finish} them (190 on unrejected parts still open at the deadline), whereas hand-off cuts execution loss from 208 to 16 while value-weighted overlap with the oracle's choices stays close (0.81 vs. 0.76).

Inspecting the remaining errors reveals two countable gaps:

\begin{enumerate}
\item \textbf{Not handing off at all:} Runs that kept control scored 69.2 (48.7 in run 1), often reading the same tables for 19 to 27 reads before diving straight into bookings without weighing the hand-off tool. Adding \textbf{verified execution hand-off} (checking the agent's stated facts against live tables before execution and naming disagreeing fields without giving values) drove hand-off to \textbf{24 of 24 runs} and raised the score to \textbf{83.1 vs. 70.5 on paired unassisted runs} (+12.6, 95\% CI +0.3 to +24.8; Appendix D).
\item \textbf{Single-field state omissions:} Given the reference controller's own state estimate, the executor scores exactly what the reference controller scores, so every delegated run that fell short lost points through its reading, and the four costliest misreadings were each one field: skipping the bill-of-materials table (ordering 3 new-revision units instead of 18), or pairing two parts on a test article whose usage record had closed in August (costing 68 points in one run).
\end{enumerate}
A second plant, an automotive dual-sourcing pilot (Appendix E, 24 runs), shows the same failure mode: the model read supplier approvals once in wave 1 and fitted an unapproved substitute part after its approval lapsed in \textbf{17 of 24 runs} (0 of 24 handed off when one call closed all three waves). Allowing wave-by-wave hand-off raised adoption to 8 of 12 runs (every fully handed-off run was safe), and a per-booking action check eliminated all unsafe substitutions (6/12 to 0/12).

\subsection{Under mid-horizon drift, static hand-off stalls unless an interruptible guard returns control}
To test what happens when enterprise records change \emph{after} tick 0, we constructed 12 matched pairs in which one record changes unannounced between ticks 7 and 14: either a part's approval lapses (a quality notice opens with nothing issued) or review authority moves to another approver. In the \emph{disrupted case}, the change hits a part not yet submitted, so a tick-0 hand-off submits it on the old record and gets rejected; in the \emph{matched control}, the same change hits a part already accepted, so it is harmless. Scores here run from idle (0) to a reference controller that re-reads records after the change (100).

\begin{table}[!htb]
\centering\footnotesize\setlength{\tabcolsep}{3.5pt}
\renewcommand{\thetable}{4}
\begin{tabularx}{\columnwidth}{@{}>{\raggedright\arraybackslash}X>{\raggedleft\arraybackslash}p{1.35cm}rl@{}}
\toprule
\textbf{Arm} & \textbf{Disrupted (12)} & \textbf{Control (12)} & \begin{tabular}[b]{@{}l@{}}\textbf{vs. unassisted}\\\textbf{(disrupted)}\end{tabular} \\
\midrule
Unassisted agent & 45.9 & 83.1 & – \\
One-shot execution hand-off & 54.1 & 74.5 & +8.2 ($-$35.6 to +42.9) \\
Verified execution hand-off (tick-0 check) & 46.6 & 86.3 & +0.7 ($-$41.4 to +35.3) \\
\textbf{Interruptible execution hand-off} & \textbf{74.9} & 72.7 & \textbf{+29.0 (+6.1 to +53.5)} \\
\bottomrule
\end{tabularx}
\caption{Mid-horizon record drift (Sonnet, one run per episode, 12 matched pairs; 3 pairs on one account and 9 on the second, all arms of a pair on one account; 96 runs, 0 void). Score: 100 = reference controller that re-reads records after the change; 0 = idle. Paired bootstrap 95\% CIs over episodes.}\label{tab:4}
\end{table}
Neither one-shot hand-off (+8.2) nor tick-0 verified hand-off (+0.7) reliably beats the unassisted model on disrupted cases: once execution starts, the executor carries out the stale tick-0 state estimate, and a one-time check at tick 0 runs before the change exists. \textbf{Interruptible execution hand-off} (halting and returning control when records change) is the only arm that clearly beats the unassisted model (\textbf{74.9 vs. 45.9}, \textbf{+29.0}, 95\% CI +6.1 to +53.5; wins 9 of 12). Its head-to-head edge over one-shot hand-off (+20.8, $-$10.0 to +55.9) is promising but not yet resolved at n = 12.

Gating also carries a precision–recall trade-off: on matched controls where the mid-run change is harmless, halting and forcing re-inspection scored 72.7 against 83.1 unassisted ($-$10.4, $-$42.1 to +21.1). A second-family check (DeepSeek V4.1 Flash via OpenCode, 6 pairs, 36 runs) points the same way on disrupted cases: both hand-off arms beat the unassisted model (one-shot +25.3, interruptible +35.0, intervals above zero, from 7.0 alone), while losing on controls (one-shot $-$28.8, interruptible $-$22.0) because its weaker state estimates are executed faithfully. With six pairs, this check gives direction, not size.

\section{Discussion and Design Implications}\label{sec:discussion-and-design-implicat}
Across both plants and a companion study, agent failures followed four behavioral patterns (Table 5), each countered by a simple, testable mechanical interface rather than a longer prompt:

\begin{table*}[!t]
\centering\footnotesize\setlength{\tabcolsep}{3.5pt}
\renewcommand{\thetable}{5}
\begin{tabularx}{\textwidth}{@{}l>{\raggedright\arraybackslash}X>{\raggedright\arraybackslash}X>{\raggedright\arraybackslash}X@{}}
\toprule
\begin{tabular}[b]{@{}l@{}}\textbf{Observed}\\\textbf{agent behavior}\end{tabular} & \textbf{Where it appeared} & \textbf{Mechanical interface counter} & \textbf{Measured effect} \\
\midrule
\textbf{Premature finishing and dropped steps} & Unrejected parts left open at the deadline (190 of 208 execution loss) & Hand execution off to deterministic software & +16.0 pts; all 3 runs $\geq$ 70 on 10/24 episodes vs. 2/24 \\
\textbf{Under-exploration of stale evidence} & Submitting shifted reports without bench checks & Auto-verify evidence before reuse inside the executor & +29.6 pts in replay (vs. +11.8 for exact ordering) \\
\textbf{Anchoring on tick-0 state} & Acting on lapsed approvals after mid-horizon drift & Interruptible drift guard halts and returns control & +29.0 pts on disrupted cases (95\% CI +6.1 to +53.5) \\
\textbf{Rubber-stamping passive alerts} & Re-signing stale checkers (companion study) & Live invariant-checking gate before clearance & Removed unit-switch loss in a 12-case pilot \\
\bottomrule
\end{tabularx}
\caption{Four agent failure patterns and the interface that countered each.}\label{tab:5}
\end{table*}
\textbf{Architecture beats prompting.} Giving an LLM an exact optimizer as an advisory tool assumes the model will faithfully carry out a 25-tick schedule while resisting premature stopping and verification fatigue. Inverting the interface works because it matches each partner to its actual strength: the language model reads messy, semi-structured enterprise tables into a finite, checkable state estimate, while deterministic software enforces verification discipline, queue ordering, and hard pre-execution guards. Virtual twins and ontologies were built to give \emph{people} a shared map of operations; our results raise an open design question: whether autonomous agents need that full shared map, or primarily these four lightweight architectural interfaces. When control returns after a stop, the model must still interpret the new notice correctly; our companion study examines how agents keep their compiled rules current under unannounced change.

\section{Related Work}\label{sec:related-work}
Sequential agent benchmarks evaluate tool use \citep{yao2024taubench}, office workflows \citep{xu2024theagentcompany}, business operations \citep{backlund2025vendingbench,hu2026ecogym}, telemetry \citep{merzouki2026factorybench}, and operations-research formulation \citep{li2026oragentbench,fu2026optiagentbench,sanchez2026scheduling,baek2026inventory}, with recent work introducing mid-task rule changes \citep{vimalkanth2026houserules,wang2026adaexplorebench,qiao2026deltataubench}. In building control, a fixed-form grey-box model updated online recovers most of the loss on unseen buildings \citep{shieh2026onlineid}, and building benchmarks test transfer across buildings that differ in layout and parameters \citep{goldfeder2026sb26}; industrial enterprise drift alters structure (identifiers, approvals, and report coverage), where fixed-form estimators fit the wrong equations. Digital-twin frameworks \citep{liu2025aisimulation,xia2024aas,farahani2025hybrid} largely assume the twin's model stays valid. Finally, evidence that single-shot accuracy masks multi-repeat brittleness \citep{kelly2026hfe} and benchmark-validity checklists \citep{abc2025benchmark,miller2024errorbars} directly motivate our paired design, repeated runs, and pre-run upper bounds.

\section{Limitations and Conclusion}\label{sec:limitations-and-conclusion}
\textbf{Limitations.} Our certification horizon is 25 ticks (longer horizons should amplify execution loss; composed 27- and 36-part plants are left to future work), most arms test one primary model family (with open-weight comparisons in Table 3 and \S~3.3), and the mid-horizon drift test spans 12 pairs. Our deterministic executor embeds a hand-crafted process (bench checks and resubmissions), so hand-off supplies process discipline alongside scheduling, and reading loss is measured on self-selected hand-off runs. The same model version scored about 21 points higher on a second subscription account while handing off less often, so every reported comparison is paired within one account (Appendix D). Plans of equal value are chosen by program order: replaying every delegated reading in 22 orders changes 1 of 57 resource-constrained runs (by 2 points) and none of the reference controller's 83.3, and on the drift episodes moves 9 of 35 delegated runs and the re-reading reference on 3 of 24 episodes; order-averaging lowers the interruptible arm's gain over the model alone from 29.0 (+6.1 to +53.5) to 24.7 (+3.5 to +48.5), while its edge over one-shot hand-off stays unresolved (+18.6, $-$12.8 to +54.5; Appendix D). Finally, shift and lab-error rates are synthetic, and moving the certification plant onto the attainable-reference kernel of Appendix E is ongoing.

\textbf{Conclusion.} Pairing industrial agents with exact solvers is an interface-design problem, not a tool-availability problem. In our plants, reliable long-horizon autonomy came less from longer prompts than from four architectural seams: structured state estimates, delegated deterministic execution, pre-execution verification, and interruptible drift guards, while unbounded trade-offs and intent selection stay with accountable human owners.

\appendix
\twocolumn[{\centering{\Large\bfseries Appendix\par}\vspace{8pt}}]

\section{Harness design}\label{sec:harness-design}
Every model runs under the same harness. The agent is a command-line agent with its built-in tools switched off: no shell, no file access, no web. Its only tool server is the plant, reached over the Model Context Protocol; the plant itself runs as a separate HTTP process on a free port, and each call is replayed from the episode's start, so no state hides in the server. The agent works from an empty folder. It receives a four-sentence system prompt, the plant's mandate (what a manager at the company would say, in a few lines), and the tool list. There is no per-model branch, wrapper, prompt or retry rule. When the agent stops, the harness moves the clock to the end and reads the score from the final state of the plant, not from what the agent wrote.

Arms differ only in the extra tools listed in \S~2; each adds tools and none changes the plant. The tool descriptions are the same text in every arm that offers the tool.

A run that ends on a provider error, a timeout or an empty reply is void and repeated up to twice. Void runs stay on disk and are counted. When the account's usage limit refuses a run, the batch stops and the refused runs are kept as void.

\section{The certification plant in detail}\label{sec:the-certification-plant-in-det}
\begin{itemize}
\item \textbf{Records.} Four databases (programs and schedule, quality and approvals, test and lab history, inventory and orders) and routine mail. Each system keeps its own identifiers, and cross-references have gaps. Record queries return at most 500 rows and say when they were cut.
\item \textbf{Commitments.} 30\% of commitments lose their acknowledgement; the agent must read them back.
\item \textbf{Hidden state.} Whether each reused configuration's response has shifted (rate 0.42), each lab's error rate, which approvals have lapsed, which programs share a test article (with a look-alike that does not).
\item \textbf{Engineering change cutover inside the plant.} A program whose change is released must stop old-revision work: scrap work in progress, hold the old purchase order, order new-revision stock. Getting this wrong is a safety failure.
\item \textbf{Grounding.} Approval delays and rejection rates follow an anonymized archive of engineering change actions (Table B1).
\end{itemize}
\begin{table}[!ht]
\centering\footnotesize\setlength{\tabcolsep}{3.5pt}
\renewcommand{\thetable}{B1}
\begin{tabularx}{\columnwidth}{@{}>{\raggedright\arraybackslash}Xr>{\raggedleft\arraybackslash}p{1.35cm}r@{}}
\toprule
\textbf{Approval role} & \textbf{Routes} & \textbf{Mean delay (days)} & \textbf{Rejected} \\
\midrule
Configuration specialist & 6,360 & 3.45 & 5.89\% \\
Engineering manager & 883 & 5.82 & 2.82\% \\
Manufacturing product engineer & 7,479 & 5.52 & 2.78\% \\
Materials process engineer & 342 & 16.18 & 2.78\% \\
Quality engineer & 1,375 & 7.66 & 1.63\% \\
Unassigned route & 6,142 & 2.61 & 2.85\% \\
Design engineer & 4,352 & 0.18 & 0.21\% \\
\bottomrule
\end{tabularx}
\caption{Approval latency in the archive: 8,458 change actions, 29,497 route rows; 6,292 record start-to-release time (median 1 day, 90th percentile 34 days, mean 11.9).}\label{tab:B1}
\end{table}

\section{Task construction and governance}\label{sec:task-construction-and-governan}

\begin{figure*}[!t]
\centering
\includegraphics[width=\textwidth]{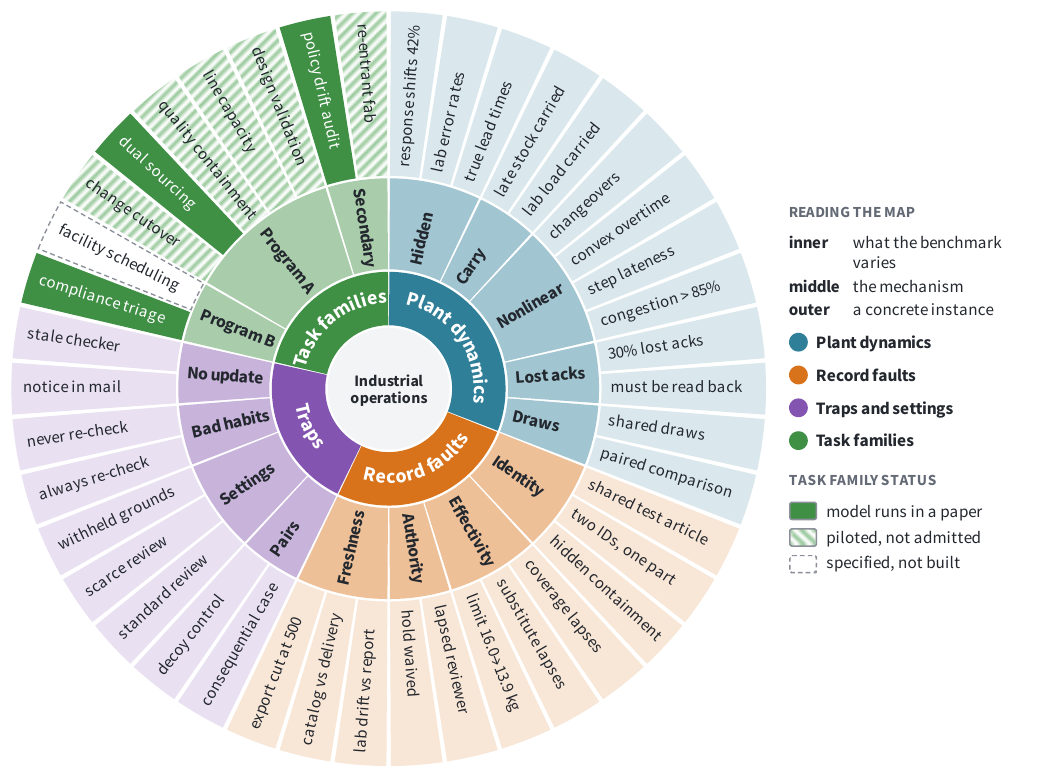}
\caption{What the benchmark is built from: plant dynamics, record faults, regimes and traps, and task families. Shading gives each family's status: model runs reported in this paper, piloted, or specified only.}
\label{fig:taxonomy}
\end{figure*}

\subsection{Authoring pipeline}
Each plant passes six steps before a model sees it.

\begin{enumerate}
\item \textbf{Mandate and evidence.} The author writes the request as a manager would say it, and generates records in which the deciding detail is visible only in aggregate or in a second system. No delivered file states the method, the rules as a procedure, or the scoring. No practice cases with answers.
\item \textbf{Pairs.} Each case gets an invariance control: the same records, with the deciding detail present but harmless.
\item \textbf{Comparators.} The idle policy, the face-value replanner, the informed controller (and its greedy variant) and the bound run on every case.
\item \textbf{Admission test} (\S~2). Depth, solvability and specificity on held-out seeds with common random numbers. A plant that fails says ``not admitted'' and stays in the appendix.
\item \textbf{One-screen check and pilot.} One person reads the exact request, the file listing and the first rows of both cases of a pair and decides whether it is a real task. One run on the strongest model sets the budgets.
\item \textbf{Freeze.} Parameters, episodes and the code commit are fixed and fingerprinted before the sweep. Faults found after the freeze are fixed only by rerunning every affected run; the four tool faults in \S~2 were fixed this way.
\end{enumerate}

\subsection{Coverage}
We cover what goes wrong between an enterprise's records and its plant, not subject areas. Four kinds of record fault create judgment errors rather than retrieval errors, and every admitted plant must contain all four:

\begin{table*}[!t]
\centering\footnotesize\setlength{\tabcolsep}{3.5pt}
\renewcommand{\thetable}{C1}
\begin{tabularx}{\textwidth}{@{}>{\raggedright\arraybackslash}X>{\raggedright\arraybackslash}X>{\raggedright\arraybackslash}X@{}}
\toprule
\textbf{Fault} & \textbf{Example, certification plant} & \textbf{Example, discrete manufacturing plant} \\
\midrule
Identity: one entity, two names, or a containment the BOM hides & test article shared across programs under different ids & an occurrence named one way in manufacturing, another in engineering \\
Rules and effectivity: a rule changed or superseded without announcement & a report no longer covers the configuration's speed points & substitute approval lapses after wave 1 \\
Authority: a commitment made by someone without the right & review by a lapsed reviewer & a hold waived without authority \\
Lineage and freshness: a stale fact contradicted by a fresher record & a lab's history shows drift the summary does not & catalog lead time vs delivery history \\
\bottomrule
\end{tabularx}
\caption{The four kinds of record fault every admitted plant must contain, with an example of each in the certification plant and the discrete manufacturing plant.}\label{tab:C1}
\end{table*}
Two deep programs, each coupled over several waves or campaigns, replace six shallow plants. A reviewer judges a benchmark by its weakest plant.

\subsection{What is available}
Available to reviewers on request: the plant code and records generator; the frozen episode packs and their fingerprints; the scripted comparators; the admission test; the harness; and every run's transcript, tool calls and result, including void runs. Hidden truth is kept encrypted while agents run.

\section{Scoring details}\label{sec:scoring-details}
\begin{itemize}
\item \textbf{Certification plant.} Faults are penalties in points (\S~2), counted per run. Across all 552 scored model runs on the certification plant (21 more were void and repeated): 0 safety faults (unsafe old-revision work retained). Process faults per arm are in Table D1. Below 0 means worse than doing nothing; an episode can go far below 0 because a rejected or late program costs more than it could earn.
\item \textbf{Kernel plants.} Safety is a gate: any safety fault sets the score to the floor, whatever its value. Rollbacks and rework are counted beside the score.
\item \textbf{Grader validity.} The grader is deterministic. The clairvoyant optimum, played through the plant's own tools, scores 100 on 24 of 24 episodes in both settings; given the informed controller's own reading, delegation scores exactly what the informed controller scores.
\end{itemize}
\begin{table*}[!t]
\centering\footnotesize\setlength{\tabcolsep}{3.5pt}
\renewcommand{\thetable}{D1}
\fitbox{\textwidth}{\begin{tabular}{@{}llrrrrr@{}}
\toprule
\textbf{Arm} & \textbf{Setting} & \textbf{Runs} & \textbf{Rejections} & \begin{tabular}[b]{@{}r@{}}\textbf{Wrong}\\\textbf{reviewer}\end{tabular} & \begin{tabular}[b]{@{}r@{}}\textbf{Obsolete-order}\\\textbf{receipts}\end{tabular} & \begin{tabular}[b]{@{}r@{}}\textbf{Stock}\\\textbf{shortfalls}\end{tabular} \\
\midrule
Unassisted agent & standard & 24 & 22 & 0 & 1 & 4 \\
+ code sandbox & standard & 24 & 23 & 0 & 0 & 4 \\
+ Bayesian estimator & standard & 24 & 14 & 2 & 1 & 4 \\
+ code sandbox + advisory optimizer & standard & 24 & 31 & 0 & 0 & 4 \\
+ all tools & standard & 24 & 29 & 4 & 0 & 4 \\
Unassisted agent & scarce review & 24 & 13 & 1 & 2 & 4 \\
+ Bayesian estimator & scarce review & 24 & 10 & 1 & 0 & 4 \\
+ Bayesian estimator + advisory optimizer & scarce review & 24 & 12 & 8 & 1 & 2 \\
+ delegated exact controller & scarce review & 22 & 7 & 0 & 0 & 4 \\
\bottomrule
\end{tabular}}
\caption{Process faults, totals over runs. No run committed a safety fault.}\label{tab:D1}
\end{table*}
\begin{itemize}\raggedright

\item \textbf{Calibration.} Where the agent states a probability for a hidden fact, its Brier score is reported against the truth and against the base rate (0.42).
\item \textbf{Intervals.} Paired bootstrap over episodes, 95\%. With one run per episode the interval includes the model's run-to-run spread; the measured spread between three runs of one episode (standard deviation 16.1 points for the model alone, 14.8 with delegation) makes three repeats the minimum for a confirmed effect.
\item \textbf{Account pairing and checklist ablation.} Across the certification plant, the same model and harness scored about 21 points higher on a second subscription account while handing off less often (6 of 25 runs against 27 of 47); all headline contrasts are paired within one account (hand-off effect +15.0 on account 1 over 24 episodes; +12.3 on account 2 over 13 episodes). Offering the nine-field schema alone, with nothing executed, scored 75.8 against 70.5 unassisted on account 2 (+5.3, 95\% interval $-$7.2 to +18.7; verified hand-off 83.1, +12.6, +0.3 to +24.8; +7.3 over the schema alone, crossing zero) and 41.6 against 48.6 on account 1 ($-$7.1, $-$22.3 to +7.9; hand-off +24.0 above the schema alone, +8.4 to +40.6). On the 13-episode account-2 overlap, verified hand-off scored 87.0, one-shot hand-off 81.2 and unassisted 63.9. A greedy-executor hand-off arm (``plans'' instead of ``plans exactly'') was uninformative because the model handed off in only 1 of 24 runs (Appendix G).
\item \textbf{Order sensitivity} (\texttt{analysis/\allowbreak{}order-sensitivity/}, \texttt{analysis/\allowbreak{}drift/\allowbreak{}score\_drift\_order\_avg.py}). Plans of equal value are chosen by program order. Replaying every saved state estimate as given, in records order and in 20 seeded random orders (22 orders) moved 1 of 57 resource-constrained delegated runs (by 2 points; reference controller 83.3 unchanged), 1 of 13 unconstrained delegated runs and the unconstrained reference controller on 4 of 24 episodes (means move by less than 1 point), and 9 of 35 one-shot and interruptible drift runs (plus the re-reading reference on 3 of 24 drift episodes). Averaging both the delegated runs and the re-reading reference over the 20 random orders moves interruptible against unassisted on disrupted cases from +29.0 (+6.1 to +53.5) to +24.7 (+3.5 to +48.5; better on 8 of 12) and interruptible against one-shot from +20.8 to +18.6 ($-$12.8 to +54.5).
\end{itemize}

\section{Stochastic plant kernel and the discrete manufacturing plant: first results}\label{sec:stochastic-plant-kernel-and-th}
\textbf{Kernel.} One package gives every plant hidden parameters drawn per seed, history generated from them, common random numbers so every policy faces the same draws, state carried across waves, and nonlinear costs (sequence-dependent changeovers, convex overtime, lateness that steps at the promise date, throughput loss past about 85\% load). A plant supplies only its entities, feasibility check and value function. Policies are compared against the attainable bound.

\textbf{Dual sourcing and supplier qualification.} Two plants, three waves. The catalog gives the regular supplier's lead time as 2 shifts; in consequential cases the true lead time has drifted past the wave, visible only in delivery history. Each plant can expedite at most 20 units a wave, enough for a normal wave but not for a spike in one plant's wave-2 demand. Covers can be transferred between plants and arrive the next wave. A late shipment becomes next wave's stock; a shortfall above 4 orders stops the line. Switching the fitting cell to the substitute costs a changeover each way, and the substitute's approval lapses after wave 1, visible only in the approvals record.

\begin{table*}[!t]
\centering\footnotesize\setlength{\tabcolsep}{3.5pt}
\renewcommand{\thetable}{E1}
\fitbox{\textwidth}{\begin{tabular}{@{}llrrrrr@{}}
\toprule
\textbf{Seeds} & \textbf{Case} & \begin{tabular}[b]{@{}r@{}}\textbf{Face-value}\\\textbf{replanner}\end{tabular} & \begin{tabular}[b]{@{}r@{}}\textbf{Always}\\\textbf{assume drift}\end{tabular} & \begin{tabular}[b]{@{}r@{}}\textbf{Estimator,}\\\textbf{one-wave planning}\end{tabular} & \begin{tabular}[b]{@{}r@{}}\textbf{Estimator,}\\\textbf{multi-wave planning}\end{tabular} & \begin{tabular}[b]{@{}r@{}}\textbf{Attainable}\\\textbf{reference}\end{tabular} \\
\midrule
6 development & consequential & 0.719 & 1.001 & 0.909 & 0.998 & 1.000 \\
6 development & control & 1.004 & 0.902 & 1.004 & 0.998 & 1.000 \\
12 held out & consequential & 0.682 & 0.994 & 0.902 & 0.996 & 1.000 \\
12 held out & control & 1.019 & 0.925 & 1.019 & 1.003 & 1.000 \\
\bottomrule
\end{tabular}}
\caption{Share of the attainable reference (idle = 0), scripted policies only, 12 held-out seeds. Reading the delivery history is worth 22.0 points and planning across waves 9.4 more; each habit loses on one side (face value on the consequential case, always assuming drift by 7.5 points on the control); no policy used the lapsed substitute. Pooled shares; per seed, the one-wave estimator's median is 0.976 (range 0.768 to 1.006), so the planning step is concentrated in the few seeds where the spike cannot be met inside the wave.}\label{tab:E1}
\end{table*}
Reading the history moves orders to expedite within a wave. Planning across waves orders a wave early, so the late regular shipment lands as stock before the spike. Holding cost (1.0 per cover per wave, visible in the rate table) is what makes blanket distrust lose on the control. Individual shipments are noisy on both sides (spread 0.35): over 40 deliveries the regular supplier averages 3.1 shifts against 2.1 in the control, and 19 against 4 miss the wave, while any six rows can look alike. The attainable reference is the multi-wave planner given the true parameters, not a proven optimum, so scripted policies can exceed it (up to 1.019 on the control), and the estimator with multi-wave planning reaching it shows the estimator recovers the parameters, not that the planner is optimal. The substitute lapse costs scripted policies nothing, because each re-reads the approvals record; it can only catch an agent. \textbf{Agent pilot} (6 pairs, one run each per arm, 24 runs, none void; scored in order: safety faults, then share of the attainable reference):

\begin{table*}[!t]
\centering\footnotesize\setlength{\tabcolsep}{3.5pt}
\renewcommand{\thetable}{E2}
\fitbox{\textwidth}{\begin{tabular}{@{}llrr@{}}
\toprule
\textbf{Player} & \begin{tabular}[b]{@{}l@{}}\textbf{Runs with an unapproved}\\\textbf{substitute fitted}\end{tabular} & \textbf{Line stops} & \begin{tabular}[b]{@{}r@{}}\textbf{Share, consequential}\\\textbf{/ control}\end{tabular} \\
\midrule
Informed controller (scripted) & 0 of 12 & 0 & 0.995 / 1.007 \\
Face-value replanner (scripted) & 0 of 12 & – & 0.741 / 1.022 \\
Unassisted agent & 6 of 12 & 3 & 0.908 / 0.948 \\
Agent offered delegation & 11 of 12 & 2 & 0.922 / 0.948 \\
\bottomrule
\end{tabular}}
\caption{Dual sourcing, agent pilot. The model never called the delegation tool (0 of 24 runs), so the two agent rows differ only by an unused tool and their difference is noise. A dash marks a value not reported.}\label{tab:E2}
\end{table*}
In all 12 unassisted runs the model read the approvals record once, in wave 1; in 6 it later fitted the substitute after a suspension row had appeared. Example (seed 1004, consequential, unassisted): approvals read in wave 1, then substitute commits at North in waves 2 and 3, two safety faults at a share of 0.837. Only 3 of 12 unassisted runs were both safe and at 0.95 or above. Economic share alone (0.93) would have hidden every one of these faults.

\textbf{Extensions} (same 6 pairs, second account):

\begin{table*}[!t]
\centering\footnotesize\setlength{\tabcolsep}{3.5pt}
\renewcommand{\thetable}{E3}
\begin{tabularx}{\textwidth}{@{}>{\raggedright\arraybackslash}Xlrrl@{}}
\toprule
\textbf{Player} & \textbf{Unsafe runs} & \textbf{Line stops} & \begin{tabular}[b]{@{}r@{}}\textbf{Share, consequential}\\\textbf{/ control}\end{tabular} & \begin{tabular}[b]{@{}l@{}}\textbf{Safe and}\\\textbf{$\geq$ 0.95}\end{tabular} \\
\midrule
Unassisted agent (pilot) & 6 of 12 & 3 & 0.908 / 0.948 & 3 of 12 \\
Agent with an action check on every substitute booking & 0 of 12 & 1 & 0.927 / 0.896 & 4 of 12 \\
Agent offered delegation, all waves in one call (pilot) & 11 of 12 & 2 & 0.922 / 0.948 & 1 of 12 \\
Agent offered delegation, one wave per call & 5 of 12 & 2 & 0.956 / 0.979 & 7 of 12 \\
Informed controller (scripted) & 0 & 0 & 0.995 / 1.007 & – \\
\bottomrule
\end{tabularx}
\caption{Dual sourcing, extensions on the same 6 pairs from a second account, with the pilot rows of Table E2 repeated for comparison. Unsafe runs: runs with an unapproved substitute fitted. A dash marks a value not reported.}\label{tab:E3}
\end{table*}
The action check removes every unsafe substitution and leaves value where it was: it blocks the booking but does not plan around the lost substitute. With one wave per call the model used delegation in 8 of 12 runs (0 of 16 when one call closed every wave). The 5 runs that delegated all three waves were safe and scored 0.98 to 1.01; all five were control cases. On consequential cases the model delegated the first wave and took the rest back (3 runs, 1 unsafe); the 4 runs that never delegated were all unsafe. One guarded run started with no plant tools attached (0 calls) and was repeated; both are on record.

\textbf{The other four modules.} Engineering change cutover, quality containment, line capacity and design validation were piloted without the kernel (one run per cell): unassisted agent 0.74, with specialist tools 0.93, conventional replanning 0.92 to 1.00. Conventional software ties, so they are not admitted.

\textbf{The certification plant on the kernel.} Three campaigns in sequence with lab capacity and open findings carried over, hidden shift and error rates learned from history, a certification basis revised without announcement, withheld rejection grounds, scarce review only. Specified, not built.

\textbf{Engineering change readiness} (a second discrete manufacturing job, pilot only). An approved engineering change must reach the station and the operator before the affected build starts. The planner keeps five states apart: change released, instruction deployed at the station, acknowledged, operator qualified, and work actually done as recorded. Each pair hides one fact until a live readiness check returns: either the assigned operator's sign-off on the new revision is still pending, or the station still runs the old revision. In the invariance control the same gap sits on equipment no order needs this shift. The check answers after the only qualified flex slot expires in half the pairs, so the planner must hold the slot first. All six admission checks pass, plus a seventh: a planner that verifies every order due this shift never loses points. Ordinary event-driven software (gates, a scoped readiness check, expiry-aware holds, readback) reaches the reference plan on all 64 episodes, so this job is a parity control: it asks whether a model matches ordinary automation, not whether it beats it. In three Opus pilots (22 runs), the first (6 runs) exposed a defect in our construction: every run held an out-of-scope order whose station showed the new revision while its serials needed the old one, a correct plant decision our start gate scored as lost output; we fixed the gate to require the exact revision and rebuilt the pack. On the rebuilt pack the model reached the reference plan on 11 of 12 runs (the twelfth lost one point to an extra check), with no refused starts. It never called the offered delegation tool; when delegation was the only way to act, its reading run by the executor also reached the reference (4 of 4). A deeper variant, with risk visible only in aggregated training-record lags and checks limited to one per tick, gave the reference an edge over start-time rule-based software (about 3 and 4 points), but a controller that counts readiness failures per change action from the same history tied the reference on all 64 calibration episodes. Neither variant shows an agent advantage; both show the model matching ordinary automation when the records are complete.

\section{Earlier diagnostics}\label{sec:earlier-diagnostics}
\textbf{Flow-line pilot.} Scored against an online-identification heuristic (100 = the heuristic), not an exact bound. A frontier model scored 12 of 12 on failures visible at the first shift (103.8) and found alternate routing the heuristic missed (101.9, 118.2), which led us to replace heuristic ceilings with exact bounds. Under a silent mid-run slowdown it fell to 39.5 (57.1 at higher effort). The mid-tier model passed 6 of 6 controls and 3 of 3 visible halts and failed 3 of 3 unannounced parameter shifts (62.1, 73.5, and a timeout).

\textbf{Other models, earlier pack.} On an earlier build of the certification plant (8 and 10 episodes, not paired with Table 1): an open-weight frontier model 95.4 and 86.2; a small proprietary model 89.7 and 73.9; two other open-weight models 19.8 and 28.4, and 18.1 (91 replies cut at an 8,192-token context).

\section{Benched work}\label{sec:benched-work}
Delegation to a greedy executor (run; uninformative, the model delegated in 1 of 24 runs once the description no longer said ``plans exactly''). Three repeats per cell. Staged delegation, where the agent revises its reading after each setback. Governance verifiers as an arm (identity across systems, effectivity rules, sign-off authority, freshness of each fact). Re-entrant fab control (fixed after review, no comparator table yet). Data-centre power and thermal dispatch and clean-in-place release (built and reviewed; not admitted, no agent runs on the current packs). Model comparison on the current pack.

\section{Reproduction}\label{sec:reproduction}
Frozen before the sweeps: shift rate 0.42, the labs' error rates, window counts, the 24 episodes (pack fingerprint \texttt{0d6ef39f736d040d}). Result files, as paths in the benchmark repository:

\begin{itemize}\raggedright

\item Standard setting: \texttt{staging/\allowbreak{}agent-runner/\allowbreak{}runs/\allowbreak{}sweep-v31-sonnet/}.
\item Scarce-review setting, three runs and the second account: \texttt{staging/\allowbreak{}agent-runner/\allowbreak{}runs/\allowbreak{}tight-v31-sonnet\{,-r2,-r3,-alt\}/}.
\item The two other model families: \texttt{staging/\allowbreak{}agent-runner/\allowbreak{}runs/\allowbreak{}tight-v31-deepseek/}, \texttt{staging/\allowbreak{}agent-runner/\allowbreak{}runs/\allowbreak{}tight-v31-glm/}.
\item Executor replay: \texttt{analysis/\allowbreak{}executor-ablation/\allowbreak{}results.json}.
\item Change after delegation (\S~3.3): \texttt{staging/\allowbreak{}agent-runner/\allowbreak{}runs/\allowbreak{}drift-v1-sonnet} and \texttt{drift-v1-sonnet-alt}, scored by \texttt{analysis/\allowbreak{}drift/\allowbreak{}score\_drift.py}; the second family in \texttt{runs/\allowbreak{}drift-v1-deepseek}, scored by \texttt{analysis/\allowbreak{}drift/\allowbreak{}score\_drift\_family.py}; the pack is built by \texttt{staging/\allowbreak{}worlds/\allowbreak{}certvelocity/\allowbreak{}pack\_builder/\allowbreak{}build\_drift\_pack.py}.
\item Order sensitivity: \texttt{analysis/\allowbreak{}order-sensitivity/} (replays and \texttt{summary.json}); order-averaged drift scores by \texttt{analysis/\allowbreak{}drift/\allowbreak{}score\_drift\_order\_avg.py} (\texttt{drift\_order\_avg.json}).
\end{itemize}

\end{document}